\documentclass[11pt]{article}
\usepackage[margin=1in]{geometry}
\usepackage[T1]{fontenc}
\usepackage{lmodern}
\usepackage{microtype}
\usepackage{amsmath,amssymb,amsthm}
\usepackage{booktabs}
\usepackage{graphicx}
\usepackage{xcolor}
\usepackage[numbers,sort&compress]{natbib}
\usepackage[colorlinks=true,linkcolor=blue!50!black,citecolor=blue!50!black,urlcolor=blue!50!black]{hyperref}
\usepackage{algorithm}
\usepackage[noend]{algpseudocode}
\usepackage{tikz}
\usetikzlibrary{positioning,arrows.meta,fit,backgrounds,calc,cd}
\usepackage{caption}
\usepackage{adjustbox}

\newtheorem{proposition}{Proposition}
\newtheorem{corollary}{Corollary}
\theoremstyle{remark}
\newtheorem{remark}{Remark}

\newcommand{\A}{\mathcal{A}}
\newcommand{\Sy}{\mathcal{S}}
\newcommand{\Da}{D_{\alpha}}
\newcommand{\conj}[1]{\overline{#1}}
\newcommand{\Fh}{\widehat{\mathcal{F}}}
\newcommand{\Xs}{\mathcal{X}}
\renewcommand{\Re}{\operatorname{Re}}

\title{Differentiation--Fourier Duality:\\Frequency-Resident Training for Fourier Neural Operators}
\author{Xinyang Wen}
\date{}

\begin{document}
\maketitle

\begin{abstract}
Fourier neural operators (FNOs) and related frequency-domain networks are a standard tool for learning surrogates of partial differential equations, yet training them is limited by GPU memory and memory bandwidth rather than arithmetic.
Every spectral layer moves several full-resolution tensors through high-bandwidth memory (HBM), and automatic differentiation keeps full-resolution activations of every layer until the backward pass.
We observe that the gradient of a truncated spectral layer is itself a truncated spectral computation: the adjoint of the truncated real DFT is the truncated inverse DFT and vice versa, up to a diagonal Hermitian weight on the retained modes.
The backward pass can therefore stay in the truncated spectrum and leave it only inside tiles held in on-chip memory.
We build DFD on this observation: a family of fused GPU kernels in which the truncated transforms are FP16 matrix products on Tensor Cores, the forward and the backward pass share the same tiled transforms, only truncated spectra and layer inputs are stored, and spatial pre-activations are recomputed tile by tile on chip.
On the nine 2D datasets of The Well, training the benchmark's own FNO on A100 and H200 GPUs, DFD is 2.4--3.5$\times$ faster than the neuraloperator library.
Frequency residency and the fused adjoint backward make the Fourier layers 1.54--1.58$\times$ faster than the same transforms under automatic differentiation and cut the memory they keep for the backward pass from 7.1 to 4.2 activation sizes.
On four stacked Fourier layers at $1024^2$, a DFD training step is 16$\times$ faster with 22$\times$ less memory than FP32 PyTorch; fusion accounts for 2.5$\times$ of the time and 6$\times$ of the memory.
With head-only checkpointing, DFD trains the full model 2.3--3.3$\times$ faster than neuraloperator in FP32 with 3.5--3.8$\times$ less memory, and fits 3.4--3.8$\times$ larger batches (6$\times$ at $2048^2$ on the A100).
On 2D Navier--Stokes, DFD matches the final test error of FP32 training to within 0.2\% on three seeds and reaches it 3.7$\times$ sooner in wall-clock time.
\end{abstract}

\section{Introduction}
\label{sec:intro}

Neural operators learn maps between function spaces and have become a common way to build fast surrogates for physical simulation~\cite{kovachki2023neural}.
The Fourier neural operator (FNO)~\cite{li2021fno} is the most widely used of them: each layer transforms its input to the frequency domain, mixes channels on a small set of retained low-frequency modes, transforms back, and applies a pointwise nonlinearity.
FNOs and their variants are used for weather forecasting~\cite{pathak2022fourcastnet,bonev2023sfno}, as token mixers in vision models~\cite{guibas2022afno,rao2021gfnet}, and as the reference baseline in recent large PDE benchmarks such as PDEBench~\cite{takamoto2022pdebench} and The Well~\cite{ohana2024well}.

Training these models is bounded by memory traffic and memory capacity rather than by arithmetic.
A standard spectral layer (\texttt{rfft2}, mode mixing, \texttt{irfft2}, bias, activation) reads and writes several full-resolution tensors in HBM, while the mode mixing itself touches only the retained modes, about 0.1\% of the spectrum for The Well's FNO at $512^2$.
Automatic differentiation then keeps the full-resolution pre-activation of every layer until the backward pass.
For a 4-layer FNO with 128 hidden channels at $512\times512$ and batch 16, the activations kept for the backward pass alone occupy 16 GB in FP16.
The usual remedies trade one for the other: activation checkpointing~\cite{chen2016checkpoint} saves memory by recomputing whole layers, and CPU offloading saves memory by moving activations over PCIe.

IO-aware kernel design has removed similar bottlenecks elsewhere.
FlashAttention~\cite{dao2022flashattention,dao2024flashattention2} computes exact attention without writing the attention matrix to HBM and recomputes it in the backward pass; FlashFFTConv~\cite{fu2024flashfftconv} fuses long FFT convolutions onto Tensor Cores.

For FNOs, TurboFNO~\cite{wu2025turbofno} fuses the FFT, the mode GEMM and the inverse FFT of the forward pass.
Training adds the backward pass and the memory kept for it, which dominate for spectral layers; DFD brings IO-aware fusion to both.

\paragraph{Key observation.}
Training an operator uses the operator in the forward pass and its adjoint in the backward pass.
Let $\A:\Xs\to\Fh$ be the truncated real DFT, from a field on the grid, $\Xs=\mathbb{R}^{H\times W}$, to its retained modes, $\Fh=\mathbb{C}^{M_h\times M_w}$, and let $\Sy:\Fh\to\Xs$ be the truncated real inverse DFT.
The two are each other's adjoint up to a diagonal weight $\Da$ on the retained columns, which comes from Hermitian symmetry (Proposition~\ref{prop:adjoint}):
\begin{equation*}
  \A^{*}(G) = \Sy\big(G\,\Da^{-1}\big), \qquad \Sy^{*}(Z) = \A(Z)\,\Da .
\end{equation*}
The backward pass of a spectral layer is therefore built from the same two transforms as its forward pass.
The only operation that needs spatial data is the pointwise derivative of the activation, and the pre-activation it needs is a function of the small truncated spectrum.
For a pure spectral layer, the gradient computation and the spectral computation therefore fuse into one family of kernels that stores no full-resolution tensor between the forward and the backward pass.

\paragraph{Two obstacles.}
Two obstacles stand in the way, and DFD addresses each.
(i) The nonlinearity must be applied in the spatial domain, which in a layer-by-layer implementation sends a full-resolution activation through HBM between consecutive spectral layers.
We write the truncated transforms as small dense matrices, as DRIFT~\cite{drift2026} does, and evaluate the composition ``inverse transform, bias, activation, forward transform'' tile by tile, so that a spatial tile exists only in registers and shared memory and the on-chip working set does not depend on the grid size (Algorithm~\ref{alg:fwd}).
(ii) The backward pass needs the forward pre-activation.
We keep only the truncated spectrum and recompute each pre-activation tile inside the fused backward kernel, which evaluates the adjoint transforms in the same tiled form (Algorithm~\ref{alg:bwd}).
The recomputation replaces full-resolution reads and writes with on-chip arithmetic; at $1024^2$, a training step of four stacked spectral layers runs 2.5$\times$ faster with fusion than without it, and 16$\times$ faster than FP32 PyTorch (Section~\ref{sec:exp-kernel}).
For the standard FNO block with a pointwise linear skip connection, the same idea reduces what each layer keeps for the backward pass to its input alone.
That property also changes how DFD should be checkpointed: checkpointing only the lifting and projection networks gives DFD the memory of per-layer checkpointing without recomputing any Fourier layer.

\paragraph{Contributions.}
This paper contributes the following.
\begin{itemize}
  \item \textbf{Adjoint closure as a design rule for training kernels.} The adjoint of the unitary DFT is its inverse; Proposition~\ref{prop:adjoint} states the exact form for the truncated real transforms of an FNO, with the Hermitian weight $\Da$, and Remark~\ref{rem:metric} reads $\Da$ as the metric under which $\Sy$ is the Moore--Penrose inverse of $\A$. From this we derive that the backward pass of a spectral layer is a spectral layer, which tensors it needs, and which it can recompute (Corollary~\ref{cor:backward}, Proposition~\ref{prop:io}).
  \item \textbf{Frequency residency.} The bridge kernel evaluates inverse transform, bias, activation and the next forward transform tile by tile, so that consecutive spectral layers exchange only truncated spectra (Section~\ref{sec:fwd}).
  \item \textbf{Fused adjoint backward.} One kernel recomputes the pre-activation from the kept spectrum and evaluates the adjoint transforms on the same tiles, so the backward pass of a pure spectral layer keeps only $\hat Y_\ell$ (Section~\ref{sec:bwd}).
  \item \textbf{Storage rule for skip layers and head-only checkpointing.} For the standard FNO block, each layer keeps its input and its spectrum; checkpointing only the lifting and projection networks then follows from that rule (Section~\ref{sec:skip}).
  \item \textbf{Evaluation} on all nine 2D datasets of The Well with the benchmark's own FNO, on A100 and H200 GPUs, against seven neuraloperator configurations (Section~\ref{sec:exp}).
\end{itemize}

\paragraph{Components from prior work.}
DFD builds on the following, which we use as published.
\begin{itemize}
  \item The FNO layer~\cite{li2021fno} and its neuraloperator implementation~\cite{kossaifi2024library}, including the pointwise skip connection; The Well's models and datasets~\cite{ohana2024well}.
  \item The truncated DFT written as per-dimension dense basis matrices, as in DRIFT~\cite{drift2026}.
  \item Tiling with on-chip recomputation in the backward pass, as introduced for attention by FlashAttention~\cite{dao2022flashattention}.
  \item FP16 storage with FP32 accumulation~\cite{micikevicius2018mixed}; the real $2\times2$ block form of a complex matrix product; batched GEMMs in cuBLAS.
  \item Triton~\cite{tillet2019triton} for the kernels and PyTorch custom autograd functions~\cite{paszke2019pytorch} for the integration.
  \item Activation checkpointing~\cite{chen2016checkpoint}, \texttt{torch.compile} and its activation memory budget~\cite{ansel2024pytorch2}, and CPU offloading~\cite{ren2021zerooffload}, which DFD composes with and which also serve as baselines.
  \item The Hermitian symmetry of the $l=0$ column of a real signal's half spectrum, used to define the real inverse transform (Appendix~\ref{app:hermitian}).
\end{itemize}

\paragraph{Results.}
We evaluate DFD on all nine 2D datasets of The Well with the benchmark's own FNO, against neuraloperator, the library The Well uses, in FP32, with AMP, with the mixed-precision recipe of \citet{tu2024mixed}, with activation checkpointing, with \texttt{torch.compile}, with a compiler-chosen activation memory budget and with CPU offloading.
We report DFD in two forms: with its fused kernels, and \emph{without fusion}, where the same FP16 matrix-product transforms run under automatic differentiation; the ratio between the two isolates what frequency residency and fusion add (Section~\ref{sec:exp}).
\begin{itemize}
  \item \textbf{Faster training.} At batch 16, DFD is 2.4--3.5$\times$ faster than the fastest neuraloperator configuration on every dataset. Frequency residency and the fused backward make the Fourier layers 1.54$\times$ (A100) and 1.58$\times$ (H200) faster than the same transforms under automatic differentiation. On four stacked Fourier layers at $1024^2$ and batch 16, a DFD training step takes 37.8 ms and 2.0 GB on the A100, against 602 ms and 44 GB for FP32 PyTorch (15.9$\times$, 21.7$\times$); fusion accounts for 2.5$\times$ of the time and 6.0$\times$ of the memory. Gradients agree with an FP32 reference to $3\times10^{-3}$ relative error.
  \item \textbf{Less memory, and a better trade-off.} DFD keeps one full-resolution tensor per Fourier layer for the backward pass instead of two. With head-only checkpointing it is 2.7--3.3$\times$ (A100) and 2.3--2.8$\times$ (H200) faster than neuraloperator in FP32 with 3.5--3.8$\times$ less memory, and 3.0--4.3$\times$ faster than neuraloperator with per-block checkpointing with 2.3--2.4$\times$ less memory. Fusion is what makes this memory cheap: without it, the same transforms need per-block checkpointing to reach comparable memory, at 1.35--2.02$\times$ the step time. DFD trains 3.4--3.8$\times$ larger batches than neuraloperator in FP32 (6$\times$ at $2048^2$ on the A100).
  \item \textbf{Same accuracy, sooner.} Training an FNO on 2D Navier--Stokes for 20 epochs, DFD ends within 0.2\% of the FP32 test error on three seeds and reaches that error 3.7$\times$ sooner.
  \item \textbf{Faster inference.} With CUDA Graphs, DFD is 2.5--5.5$\times$ (A100) and 2.3--4.7$\times$ (H200) faster than the fastest neuraloperator configuration at all 27 points (nine datasets, batches 1, 8 and 32), and 2.3--5.4$\times$ faster than the current neuraloperator 2.0.0. Fusion contributes 1.09--1.37$\times$ of this on the A100.
\end{itemize}

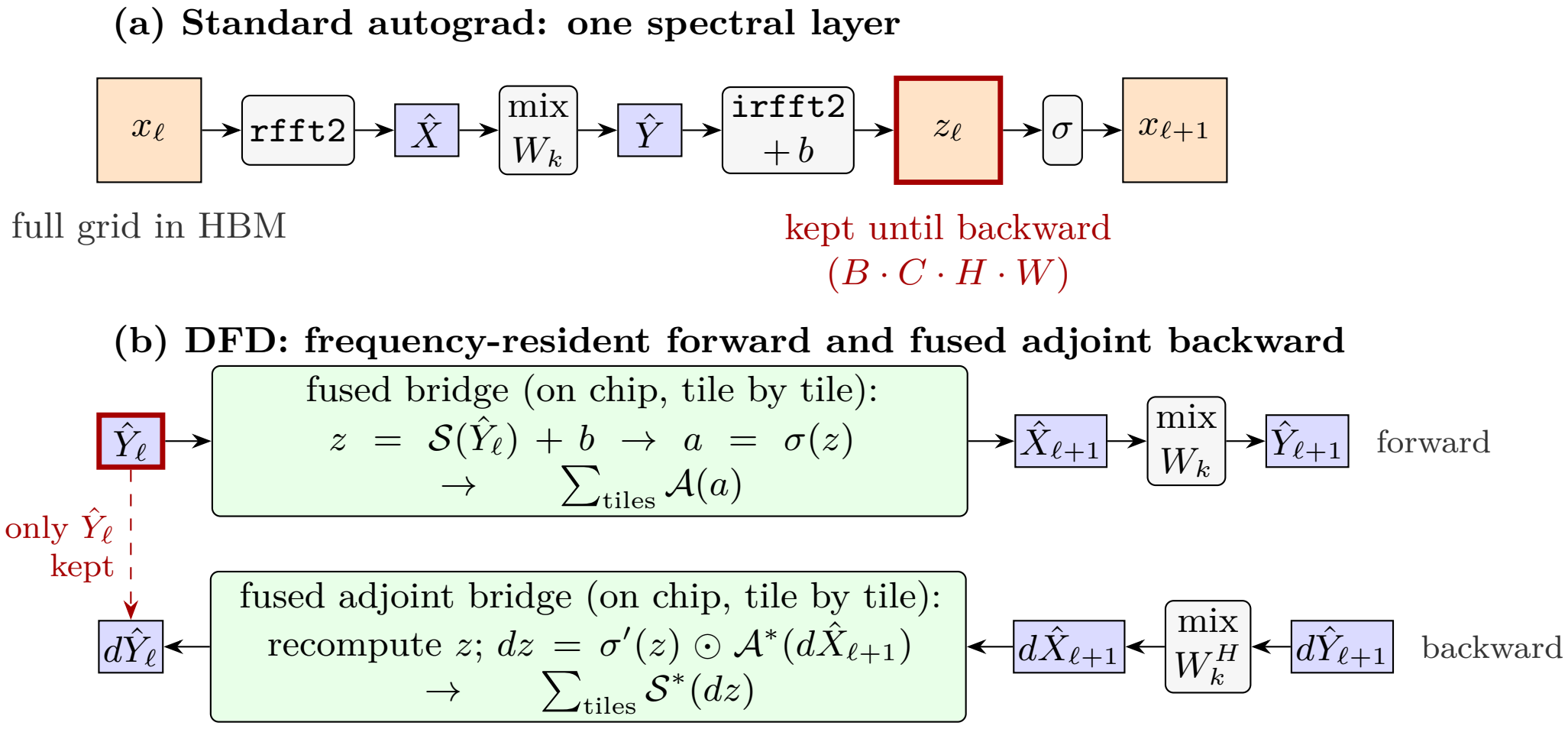
\begin{figure}[!tbp]
\centering
\begin{adjustbox}{max width=\linewidth}
\begin{tikzpicture}[
  font=\footnotesize, node distance=2.6mm and 3.4mm, >={Stealth[length=1.7mm]},
  big/.style={draw, fill=orange!22, minimum width=9mm, minimum height=9mm, align=center, inner sep=1pt},
  small/.style={draw, fill=blue!14, minimum width=5.5mm, minimum height=4.5mm, align=center, inner sep=1pt},
  op/.style={draw, rounded corners=2pt, fill=gray!7, minimum height=6mm, align=center, inner sep=2pt},
  kept/.style={line width=1.3pt, draw=red!65!black},
  lab/.style={font=\footnotesize\bfseries, anchor=west},
]
\node[lab] (ta) at (0,0) {(a) Standard autograd: one spectral layer};
\node[big, anchor=north west] (x) at (0,-0.45) {$x_\ell$};
\node[op, right=of x] (fft) {\texttt{rfft2}};
\node[small, right=of fft] (X) {$\hat X$};
\node[op, right=of X] (mix) {mix\\$W_k$};
\node[small, right=of mix] (Y) {$\hat Y$};
\node[op, right=of Y] (ifft) {\texttt{irfft2}\\$+\,b$};
\node[big, kept, right=of ifft] (z) {$z_\ell$};
\node[op, right=of z] (act) {$\sigma$};
\node[big, right=of act] (x2) {$x_{\ell+1}$};
\foreach \a/\b in {x/fft,fft/X,X/mix,mix/Y,Y/ifft,ifft/z,z/act,act/x2} \draw[->] (\a)--(\b);
\node[below=1.2mm of z, text=red!65!black, align=center] {kept until backward\\($B\cdot C\cdot H\cdot W$)};
\node[below=1.2mm of x, align=center, text=gray!40!black] {full grid in HBM};
\node[lab] (tb) at (0,-2.75) {(b) DFD: frequency-resident forward and fused adjoint backward};
\node[small, kept, anchor=north west] (Yl) at (0,-3.35) {$\hat Y_\ell$};
\node[op, fill=green!9, right=4mm of Yl, text width=64mm, minimum height=9mm] (br)
  {fused bridge (on chip, tile by tile):\\[1pt] $z=\Sy(\hat Y_\ell)+b \to a=\sigma(z)$\\ $\to\; \textstyle\sum_{\text{tiles}}\A(a)$};
\node[small, right=4mm of br] (Xn) {$\hat X_{\ell+1}$};
\node[op, right=of Xn] (mix2) {mix\\$W_k$};
\node[small, right=of mix2] (Yn) {$\hat Y_{\ell+1}$};
\draw[->] (Yl)--(br); \draw[->] (br)--(Xn); \draw[->] (Xn)--(mix2); \draw[->] (mix2)--(Yn);
\node[small, below=13mm of Yl] (dYl) {$d\hat Y_\ell$};
\node[op, fill=green!9, right=4mm of dYl, text width=64mm, minimum height=9mm] (bb)
  {fused adjoint bridge (on chip, tile by tile):\\[1pt] recompute $z$; $dz=\sigma'(z)\odot\A^{*}(d\hat X_{\ell+1})$\\ $\to\; \textstyle\sum_{\text{tiles}}\Sy^{*}(dz)$};
\node[small, right=4mm of bb] (dXn) {$d\hat X_{\ell+1}$};
\node[op, right=of dXn] (mix3) {mix\\$W_k^{H}$};
\node[small, right=of mix3] (dYn) {$d\hat Y_{\ell+1}$};
\draw[->] (dYn)--(mix3); \draw[->] (mix3)--(dXn); \draw[->] (dXn)--(bb); \draw[->] (bb)--(dYl);
\draw[->, dashed, red!65!black] (Yl)--(dYl) node[midway, left, align=right, font=\scriptsize] {only $\hat Y_\ell$\\kept};
\node[right=1mm of dYn, align=left, text=gray!40!black, font=\scriptsize] {backward};
\node[right=1mm of Yn, align=left, text=gray!40!black, font=\scriptsize] {forward};
\end{tikzpicture}
\end{adjustbox}
\caption{One spectral layer. (a) Autograd keeps the full-resolution pre-activation $z_\ell$ of every layer. (b) DFD passes only truncated spectra between layers and keeps only $\hat Y_\ell$; the backward bridge recomputes $z$ on chip. Red outline: kept for the backward pass.}
\label{fig:overview}
\end{figure}

\section{Background}
\label{sec:background}

\paragraph{GPU memory hierarchy and kernel fusion.}
A GPU has a large, comparatively slow off-chip memory (HBM; 80 GB at about 2 TB/s on an A100-80GB, 141 GB at 4.8 TB/s on an H200) and a small, fast on-chip memory (registers and up to a few hundred KB of shared memory per streaming multiprocessor).
A kernel whose arithmetic per byte of HBM traffic is low is memory-bound: its run time is set by the bytes it moves, not by its FLOPs~\cite{williams2009roofline}.
Elementwise operations, reductions and FFTs on large grids are memory-bound on current GPUs~\cite{ivanov2021data}.
Fusing several such operations into one kernel keeps intermediates on chip and removes their HBM round trips; when the backward pass needs an intermediate, it can be recomputed on chip instead of stored, as FlashAttention does for the attention matrix~\cite{dao2022flashattention}.

\paragraph{The FNO layer.}
Let $x\in\mathbb{R}^{B\times C\times H\times W}$ be a batch of $C$-channel fields on an $H\times W$ grid.
An FNO layer~\cite{li2021fno} computes
\begin{equation}
  \hat X = \mathrm{rfft2}(x)\big|_{\mathcal{K}}, \qquad \hat Y_k = \hat X_k\, W_k \;\;(k\in\mathcal{K}), \qquad z = \mathrm{irfft2}(\hat Y) + b \,[\,+\, W_{\mathrm{loc}}\, x\,], \qquad a = \sigma(z),
  \label{eq:fno}
\end{equation}
where $\mathcal{K}$ is the set of retained modes ($M_h$ frequencies along the height, half of them negative, and the first $M_w$ non-negative frequencies along the width), $W_k\in\mathbb{C}^{C\times C}$ mixes channels at mode $k$ (rows of $\hat X_k\in\mathbb{C}^{B\times C}$ are batch elements), $b$ is a per-channel bias, and $\sigma$ is a pointwise activation such as GELU.
The term in brackets is the pointwise ($1\times1$) linear skip connection that neuraloperator uses by default~\cite{kossaifi2024library}; we call a layer without it a \emph{pure spectral} layer.
A model lifts the input to $C$ channels, applies $L$ such layers and projects back.
The number of retained modes $M=M_hM_w$ is small: The Well's FNO keeps $16\times9$ modes on grids of up to $1024\times256$~\cite{ohana2024well}.

\paragraph{Truncated transforms as matrix products.}
Because only $M_h$ rows and $M_w$ columns of the spectrum are kept, the truncated 2D DFT is a pair of small dense matrix products,
\begin{equation}
  \A(x) = F_h\, x\, F_w^{\top} \in \mathbb{C}^{M_h\times M_w}, \qquad
  (F_h)_{k h} = \tfrac{1}{\sqrt{H}}e^{-2\pi i\, k h/H}, \quad (F_w)_{l w} = \tfrac{1}{\sqrt{W}}e^{-2\pi i\, l w/W},
  \label{eq:analysis}
\end{equation}
per batch element and channel, where $k$ runs over the retained height frequencies and $l=0,\dots,M_w-1$.
The truncated real inverse transform is
\begin{equation}
  \Sy(Y) = \Re\!\big(F_h^{H}\, Y\, \Da\, \conj{F_w}\big) \in \mathbb{R}^{H\times W}, \qquad \Da=\mathrm{diag}(\alpha_0,\dots,\alpha_{M_w-1}),
  \label{eq:synthesis}
\end{equation}
with $\alpha_0=1$, $\alpha_l=2$ for $0<l<W/2$, and $\alpha_{W/2}=1$ if that column is retained.
The weight $\alpha_l=2$ accounts for the negative width frequencies that a real signal's half spectrum omits.
$\Sy$ coincides with \texttt{irfft2} (orthonormal scaling) applied to the zero-padded spectrum whenever the $l=0$ column of $Y$ is Hermitian, which holds for every real-valued spatial operator (Appendix~\ref{app:hermitian}).
Written this way, both transforms run on Tensor Cores, and their cost scales with $M_w$ rather than with $\log(HW)$ of a full FFT. DRIFT~\cite{drift2026} uses this partial-DFT form for distributed FNOs. Computing it in FP16 on one GPU is the first of DFD's two steps; run on its own under automatic differentiation, we call it \emph{DFD without fusion}.

\section{DFD}
\label{sec:method}

\subsection{The adjoint of a truncated spectral layer is spectral}
\label{sec:adjoint}

We equip $\mathbb{R}^{H\times W}$ with $\langle x,x'\rangle=\sum_{h,w}x_{hw}x'_{hw}$ and $\mathbb{C}^{M_h\times M_w}$ with the real inner product $\langle Y,Y'\rangle=\Re\sum_{k,l}\conj{Y_{kl}}\,Y'_{kl}$, which is the one under which reverse-mode automatic differentiation of real and imaginary parts operates.

\begin{proposition}[Adjoint closure]
\label{prop:adjoint}
For the truncated transforms~\eqref{eq:analysis} and~\eqref{eq:synthesis},
\begin{equation}
  \A^{*}(G) = \Re\!\big(F_h^{H}\, G\, \conj{F_w}\big) = \Sy\big(G\,\Da^{-1}\big),
  \qquad
  \Sy^{*}(Z) = F_h\, Z\, F_w^{\top}\, \Da = \A(Z)\,\Da .
  \label{eq:adjoint}
\end{equation}
\end{proposition}
The proof is a direct calculation (Appendix~\ref{app:proofs}).
Between two spectral layers, the forward map is the \emph{bridge} $\hat X_{\ell+1}=\A\big(\sigma(\Sy(\hat Y_\ell)+b)\big)$ from one truncated spectrum to the next.
Its forward pass, its adjoint and the form in which DFD evaluates that adjoint fit into one commutative diagram:
\begin{equation}
\begin{tikzcd}[column sep=3.4em, row sep=2.4em, ampersand replacement=\&]
\Fh \arrow[r, "\Sy"] \& \Xs \arrow[r, "\sigma(\,\cdot\,+b)"] \& \Xs \arrow[r, "\A"] \& \Fh \& |[font=\footnotesize]| \text{forward} \\
\Fh \& \Xs \arrow[l, "\Sy^{*}"'] \& \Xs \arrow[l, "M_{\sigma'(z)}"'] \& \Fh \arrow[l, "\A^{*}"'] \arrow[d, "\Da^{-1}"] \& |[font=\footnotesize]| \text{adjoint} \\
\Fh \arrow[u, "\Da"] \& \Xs \arrow[l, "\A"] \arrow[u, equal] \& \Xs \arrow[l, "M_{\sigma'(z)}"] \arrow[u, equal] \& \Fh \arrow[l, "\Sy"] \& |[font=\footnotesize]| \text{DFD}
\end{tikzcd}
\label{eq:duality}
\end{equation}
Here $M_{\sigma'(z)}$ multiplies pointwise by $\sigma'(z)$ with $z=\Sy(\hat Y_\ell)+b$.
The middle row is the chain rule read backward, and the two outer squares are Proposition~\ref{prop:adjoint}: the left square is $\Sy^{*}=\Da\circ\A$ and the right square is $\A^{*}=\Sy\circ\Da^{-1}$.
The bottom row therefore uses the same two transforms as the forward pass, in the opposite order, with the Hermitian weight moved from the input of the inverse transform to the output of the forward transform.
Its only full-grid quantity is $z$, a function of the kept spectrum $\hat Y_\ell$.

\begin{remark}[$\Da$ as a metric]
\label{rem:metric}
Equip the truncated spectrum with the weighted inner product $\langle Y,Y'\rangle_{\alpha}=\Re\sum_{k,l}\alpha_l\,\conj{Y_{kl}}\,Y'_{kl}$.
This is the form Parseval's identity takes on the half spectrum $X$ of a real signal $x$, $\sum_{h,w}x_{hw}^2=\sum_{k,l}\alpha_l\,|X_{kl}|^2$: each column $0<l<W/2$ stands for the two frequencies $\pm l$.
With adjoints $\dagger$ taken with respect to $\langle\cdot,\cdot\rangle_{\alpha}$ on the spectrum, Proposition~\ref{prop:adjoint} reads $\A^{\dagger}=\Sy$ and $\Sy^{\dagger}=\A$, with no weight.
The vertical arrows of~\eqref{eq:duality} convert between the Euclidean gradient $G$ that automatic differentiation propagates and its representative $G\,\Da^{-1}$ under $\langle\cdot,\cdot\rangle_{\alpha}$.
With the unpaired mode $(-M_h/2,0)$, whose conjugate partner is not retained, masked, $\A$ is a partial isometry from $\Xs$ to $(\Fh,\langle\cdot,\cdot\rangle_{\alpha})$ and $\Sy=\A^{\dagger}$ is its Moore--Penrose inverse: $\Sy\A$ is the orthogonal projection onto the band-limited functions, and $\A\Sy$ is the orthogonal projection onto the range of $\A$, the spectra whose $l=0$ column is Hermitian (Appendix~\ref{app:hermitian}).
Propagating the representative $\tilde G=G\,\Da^{-1}$ in place of $G$, the adjoint of the bridge is $d\tilde Y_\ell=\A\big(\sigma'(z_\ell)\odot\Sy(d\tilde X_{\ell+1})\big)$: the two transforms of the forward bridge, with no weight.
\end{remark}

\begin{corollary}[Backward pass of a spectral layer]
\label{cor:backward}
For the layer~\eqref{eq:fno} with $\hat X=\A(x)$, $z=\Sy(\hat Y)+b\,[+W_{\mathrm{loc}}x]$ and $a=\sigma(z)$, given $da=\partial\ell/\partial a$:
\begin{equation}
\begin{gathered}
  dz = \sigma'(z)\odot da, \qquad d\hat Y = \A(dz)\,\Da, \qquad db = \textstyle\sum_{b,h,w} dz, \\
  dW_k = \textstyle\sum_{\text{batch}} \hat X_k^{H}\, d\hat Y_k, \qquad d\hat X_k = d\hat Y_k\, W_k^{H}, \qquad
  dx = \Sy\big(d\hat X\,\Da^{-1}\big) \,[\,+\, W_{\mathrm{loc}}^{\top} dz\,].
\end{gathered}
\label{eq:backward}
\end{equation}
\end{corollary}
Every linear map in~\eqref{eq:backward} is one of the two forward transforms, rescaled on the retained columns, or a mode-mixing product, so the backward pass of a spectral layer is itself a spectral layer and runs on the same tiled transforms as the forward pass.

\subsection{Frequency-resident forward pass}
\label{sec:fwd}

In a stack of pure spectral layers the activation $a_\ell$ is consumed only by the next forward transform.
DFD therefore never materializes it: between the mode mixings of layers $\ell$ and $\ell+1$ it evaluates the \emph{bridge}
\begin{equation}
  \hat X_{\ell+1} = \A\big(\sigma(\Sy(\hat Y_\ell) + b_\ell)\big),
  \label{eq:bridge}
\end{equation}
a map from one truncated spectrum to the next.
Both transforms are separable, so the bridge decomposes over row tiles $T$ of height $b_h$ and column tiles $T'$ of width $b_w$: with $U_T=F_h[:,T]^{H}\hat Y_\ell$, the pre-activation tile is $z_{T,T'}=\Re(U_T\Da\conj{F_w}[:,T'])+b_\ell$, and $\A(a)=\sum_T F_h[:,T]\sum_{T'}a_{T,T'}F_w[:,T']^{\top}$.
Algorithm~\ref{alg:fwd} runs one program per (batch element, channel) pair.
A program holds the input spectrum, one row slice $U_T$, one spatial tile and the output accumulators, so its on-chip working set is $O(M_hM_w+b_hM_w+b_hb_w)$, independent of $H$ and $W$.
All products are Tensor Core matrix multiplications (\texttt{tl.dot} in Triton~\cite{tillet2019triton}) with FP32 accumulation.
The first layer starts with a fused forward transform of the input $x$ and the last ends with a fused inverse transform and activation that writes the spatial output; between them, no full-resolution tensor is written to HBM.

Mode mixing is a batched product over the $M$ retained modes, which we run in cuBLAS.
The fused kernels write and read spectra in a mode-major layout through strides, so the GEMMs need no transposes or copies.
In the pure spectral path we store each spectrum as a $(M, B, 2C)$ real array $[\hat X_r\;\hat X_i]$ and each weight in the standard real form of a complex matrix, the $2C\times2C$ block $\left[\begin{smallmatrix}W_r & W_i\\ -W_i & W_r\end{smallmatrix}\right]$, so that a single real batched GEMM computes $[\hat Y_r\;\hat Y_i]$ for all modes.

\begin{algorithm}[t]
\caption{DFD fused bridge, forward (one program per batch element and channel)}
\label{alg:fwd}
\begin{algorithmic}[1]
\Require spectrum $\hat Y\in\mathbb{C}^{M_h\times M_w}$, bias $b_c$, bases $F_h,F_w$, weights $\Da$; tile sizes $b_h,b_w$
\State load $\hat Y$ on chip; $\textit{acc}\gets 0\in\mathbb{C}^{M_h\times M_w}$
\For{each row tile $T$ of $b_h$ rows}
  \State $U\gets F_h[:,T]^{H}\,\hat Y$ \Comment{$b_h\times M_w$, inverse transform along the height}
  \State $V\gets 0\in\mathbb{C}^{b_h\times M_w}$
  \For{each column tile $T'$ of $b_w$ columns}
    \State $Z\gets \Re\big(U\,\Da\,\conj{F_w}[:,T']\big)+b_c$ \Comment{pre-activation tile, on chip only}
    \State $V\gets V+\sigma(Z)\,F_w[:,T']^{\top}$ \Comment{forward transform along the width}
  \EndFor
  \State $\textit{acc}\gets \textit{acc}+F_h[:,T]\,V$ \Comment{forward transform along the height}
\EndFor
\State write $\hat X\gets \textit{acc}$ \Comment{$\hat X=\A(\sigma(\Sy(\hat Y)+b_c))$}
\end{algorithmic}
\end{algorithm}

\subsection{Fused adjoint backward pass}
\label{sec:bwd}

The bottom row of~\eqref{eq:duality} gives the gradient of the bridge with respect to its input spectrum,
\begin{equation}
  d\hat Y_\ell = \A\Big(\sigma'(z_\ell)\odot \Sy\big(d\hat X_{\ell+1}\Da^{-1}\big)\Big)\,\Da,
  \qquad z_\ell=\Sy(\hat Y_\ell)+b_\ell ,
  \label{eq:bridge-bwd}
\end{equation}
again a map from truncated spectra to a truncated spectrum, with the same tiled structure as the forward bridge.
Algorithm~\ref{alg:bwd} evaluates it in one kernel: for each tile it recomputes $z$ from the kept $\hat Y_\ell$, evaluates the adjoint inverse transform of the incoming gradient on the same tile, applies $\sigma'$, accumulates the bias gradient, and accumulates the adjoint of the inverse transform into $d\hat Y_\ell$.
The pre-activation, the incoming spatial gradient and $dz$ exist only as on-chip tiles.
DFD keeps only $\hat Y_\ell$ for the backward pass of a pure spectral layer.
The fused backward evaluates three tiled transforms and reads only spectra.

\begin{algorithm}[t]
\caption{DFD fused bridge, backward (one program per batch element and channel)}
\label{alg:bwd}
\begin{algorithmic}[1]
\Require kept spectrum $\hat Y$, incoming gradient $d\hat X\in\mathbb{C}^{M_h\times M_w}$, bias $b_c$; bases and tiles as in Algorithm~\ref{alg:fwd}
\State load $\hat Y$, $d\hat X$ on chip; $\textit{acc}\gets0$; $\textit{db}\gets0$
\For{each row tile $T$}
  \State $U\gets F_h[:,T]^{H}\hat Y$;\quad $G\gets F_h[:,T]^{H}\,d\hat X$
  \State $V\gets0$
  \For{each column tile $T'$}
    \State $Z\gets\Re\big(U\Da\conj{F_w}[:,T']\big)+b_c$ \Comment{recompute the pre-activation}
    \State $dA\gets\Re\big(G\,\conj{F_w}[:,T']\big)$ \Comment{$\A^{*}(d\hat X)$ on this tile, no weight $\alpha$}
    \State $dZ\gets\sigma'(Z)\odot dA$;\quad $\textit{db}\gets\textit{db}+\sum dZ$
    \State $V\gets V+dZ\,F_w[:,T']^{\top}\Da$ \Comment{$\Sy^{*}(dZ)=\A(dZ)\Da$, weight $\alpha$ on the output}
  \EndFor
  \State $\textit{acc}\gets\textit{acc}+F_h[:,T]\,V$
\EndFor
\State write $d\hat Y\gets\textit{acc}$; atomically add $\textit{db}$ to the bias gradient of channel $c$
\end{algorithmic}
\end{algorithm}

The gradients of the mixing weights and of the input spectrum, $dW_k$ and $d\hat X_k$, are batched GEMMs over the modes in the same mode-major layout.
The entry and exit transforms have their own fused backward kernels: the input gradient of the first layer is $\Sy(d\hat X\Da^{-1})$, and the exit kernel recomputes its pre-activation from $\hat Y_L$ in the same way as Algorithm~\ref{alg:bwd}.

\subsection{Layers with a pointwise skip connection}
\label{sec:skip}

The standard FNO block, and the one The Well uses, adds the pointwise linear term $W_{\mathrm{loc}}x$ to the pre-activation~\eqref{eq:fno}.
For such a layer DFD keeps exactly the input $x_\ell$ and the spectrum $\hat Y_\ell$: together they give the recomputed $z_\ell$, and the input gives $dW_{\mathrm{loc}}=dz\,x^{\top}$.
In the forward pass a fused kernel computes $\sigma(\Sy(\hat Y_\ell)+W_{\mathrm{loc}}x_\ell+b)$, writes the activation, and accumulates the next layer's forward transform from the same tile.
In the backward pass it recomputes $z_\ell$ once with the fused inverse transform, applies $\sigma'$, and obtains $d\hat Y_\ell=\A(dz)\Da$ with the fused forward transform, followed by the GEMMs for the skip path.
An autograd implementation of the same layer keeps two full-resolution tensors per layer, $x_\ell$ and $z_\ell$ (Table~\ref{tab:membreak}).
Neither $z_\ell$ nor $dz$ is kept between the passes.

\paragraph{Consequence for checkpointing.}
Per-layer activation checkpointing keeps each block's input and recomputes the block in the backward pass.
DFD's Fourier layers already keep only their input, the memory that per-layer checkpointing reaches, without recomputing a layer.
The remaining memory sits in the lifting and projection networks, which in The Well's FNO are two-layer pointwise MLPs with 256 hidden channels.
We therefore checkpoint only those two networks (\emph{head-only checkpointing}).
DFD with head-only checkpointing keeps what per-layer checkpointing keeps and recomputes no Fourier layer; the same option gives an autograd model much less, because each of its Fourier layers still keeps two tensors (Section~\ref{sec:exp-mem}).

\subsection{Memory and IO}
\label{sec:analysis}

\begin{proposition}[Kept memory and HBM traffic]
\label{prop:io}
Consider $L$ pure spectral layers with $B$ batch elements, $C$ channels, an $H\times W$ grid and $M=M_hM_w$ retained modes.
(i) Reverse-mode autograd of the standard implementation keeps $\Theta(L\,BCHW)$ values for the backward pass; DFD keeps $\Theta(L\,BCM)$ values plus the network input.
(ii) Between the entry and the exit transform, DFD reads and writes no tensor with $\Theta(BCHW)$ elements in either pass. Its HBM traffic per layer is $O(BCM+(H+W)M)$, the second term for the basis matrices, which all programs share. Any implementation that writes the activation to HBM moves $\Omega(BCHW)$ elements per layer.
(iii) The on-chip working set of one DFD program is $O(M+b_hM_w+b_hb_w)$, independent of $H$ and $W$.
With a pointwise skip connection, DFD keeps $BCHW+BCM$ values per layer and autograd keeps $2BCHW$.
\end{proposition}
At The Well's sizes the gap in (i) is large: with $M=16\times16$ (Section~\ref{sec:impl}) and a $512\times512$ grid, a full-resolution tensor holds 512 times more values than a spectrum.
The bridge costs $8HWM_w+16HM_hM_w$ FLOPs per program in the forward pass and $12HWM_w+24HM_hM_w$ in the backward pass, all on on-chip tiles, where the standard implementation moves $\Theta(BCHW)$ elements through HBM per layer in each pass.
The proof and the traffic count of the standard implementation are in Appendix~\ref{app:proofs}.

\subsection{Implementation}
\label{sec:impl}

DFD's FNO kernels are written in Triton~\cite{tillet2019triton} and called from PyTorch~\cite{paszke2019pytorch} as custom autograd functions, so a model switches to DFD by replacing its spectral layers; weights, optimizers and data pipelines are unchanged.
\begin{itemize}
  \item \textbf{Hermitian $l=0$ column.} $\Sy$ defines a real operator for any spectrum and coincides with \texttt{irfft2} when the $l=0$ column is Hermitian. In all benchmarks we project that column of the initial mixing weights to Hermitian symmetry for every method, so that all methods start from the same operator (Appendix~\ref{app:hermitian}).
  \item \textbf{Mode counts.} The Well's FNO keeps 9 width modes; they run as 16 with the extra weights held at zero, so the trained model is the 9-mode model.
  \item \textbf{Precision.} Spectra, weights and activations are stored in FP16 with FP32 accumulation in every product; the bias gradient is reduced in FP32.
  \item \textbf{64-bit tile addressing.} Each program offsets its base pointer with 64-bit arithmetic and uses 32-bit offsets inside the tile, so that tensors with more than $2^{31}$ elements (reached in the batch-capacity experiments) are addressed correctly at no measurable cost.
\end{itemize}

\section{Experiments}
\label{sec:exp}

\subsection{Setup}
\label{sec:exp-setup}

We use the FNO of The Well's benchmark~\cite{ohana2024well} as released (neuraloperator 0.3.0; $16\times16$ modes, 128 hidden channels, four Fourier layers with the $1\times1$ skip and GELU, lifting and projection MLPs with 256 hidden channels) on the nine 2D datasets of The Well, on one A100-80GB or one H200 with PyTorch 2.9.1 and Triton 3.5.1.
A training step is forward, MSE loss, backward and an AdamW~\cite{loshchilov2019adamw} update, timed eagerly; inference is timed as CUDA Graph replay.
The baseline is neuraloperator in seven configurations: FP32, AMP, the mixed-precision recipe of \citet{tu2024mixed}, per-block checkpointing, \texttt{torch.compile}~\cite{ansel2024pytorch2}, a compiler activation memory budget and CPU offloading.
Our method runs in two forms, each with checkpointing, head-only checkpointing, compilation and CPU offloading. \emph{DFD without fusion} is the first step of DFD alone: the FP16 matrix-product transforms of Section~\ref{sec:background} under automatic differentiation. It also runs with the compiler's memory budget and in FP32. \emph{DFD} adds frequency residency and the fused kernels. The ratio between the two measures what fusion adds.
A configuration counts at a data point only if its gradient is within $10^{-2}$ relative $L_2$ error of an FP32 reference; DFD's errors are $8\times10^{-4}$ to $3\times10^{-3}$, with and without fusion.
Speedups over neuraloperator divide the time of its fastest valid configuration by that of the fastest DFD configuration at each point (Appendix~\ref{app:rules}); memory is peak allocated memory, in GB of $2^{30}$ bytes.

\subsection{Training}
\label{sec:exp-train}

\begin{table}[!tbp]
\centering
\caption{Training step time at batch 16 on four of the nine datasets (all nine in Table~\ref{tab:train-full}). \emph{neuralop}: fastest neuraloperator configuration.}
\label{tab:train}
\small
\adjustbox{max width=\linewidth}{\begin{tabular}{l r | r r r | r r r}
\toprule
 & & \multicolumn{3}{c|}{A100-80GB} & \multicolumn{3}{c}{H200} \\
Dataset & $H\times W$ & neuralop ms & DFD ms & speedup & neuralop ms & DFD ms & speedup \\
\midrule
Gray--Scott & 128$\times$128 & 28.0 & 11.1 & \textbf{2.54$\times$} & 13.8 & 5.8 & \textbf{2.36$\times$} \\
Turb.\ rad.\ layer & 384$\times$128 & 86.3 & 27.1 & \textbf{3.19$\times$} & 39.0 & 13.7 & \textbf{2.84$\times$} \\
PlanetSWE & 256$\times$512 & 237.3 & 70.2 & \textbf{3.38$\times$} & 99.3 & 33.8 & \textbf{2.93$\times$} \\
Euler quadrants & 512$\times$512 & 466.5 & 150.9 & \textbf{3.09$\times$} & 197.2 & 68.6 & \textbf{2.88$\times$} \\
\midrule
All nine datasets & &  &  & \textbf{2.5--3.5$\times$} &  &  & \textbf{2.4--3.0$\times$} \\
\bottomrule
\end{tabular}
}
\end{table}

DFD is the fastest configuration on all nine datasets on both GPUs (Table~\ref{tab:train}), 2.4--3.5$\times$ faster than neuraloperator.
Its FP16 matrix-product transforms also run on non-power-of-two grids such as Turbulent radiative layer's $384\times128$, which FP16 cuFFT rejects.
Frequency residency and the fused backward make the Fourier layers 1.54$\times$ (A100) and 1.58$\times$ (H200) faster than the same transforms under automatic differentiation (per-part profile, Euler, $512\times512$, batch 8).
Section~\ref{sec:exp-kernel} measures the Fourier layers on their own.

\begin{figure}[!tbp]
\centering
\includegraphics[width=\linewidth]{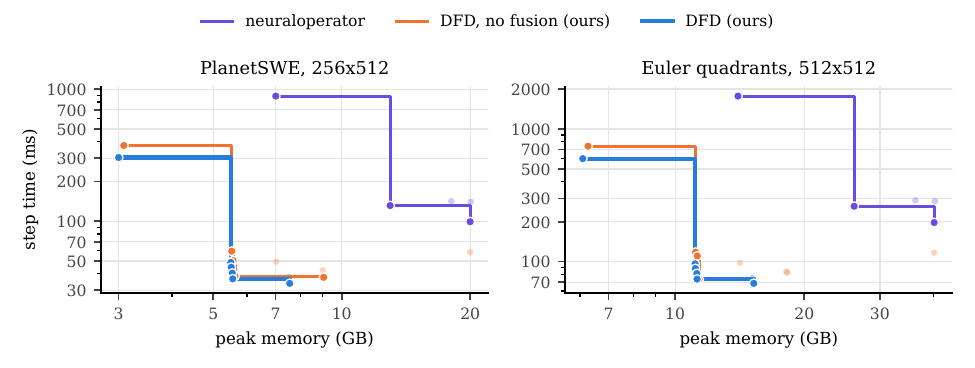}
\caption{Step time versus peak memory, H200, batch 16. Lines: the best time neuraloperator and each form of DFD reach at a given memory; faint points: their other configurations.}
\label{fig:pareto}
\end{figure}

\paragraph{Time and memory together.}
Checkpointing, compiler recomputation and offloading each trade time for memory.
In Figure~\ref{fig:pareto}, both forms of DFD lie below and to the left of neuraloperator: on all 18 dataset--GPU pairs, every neuraloperator configuration is slower and uses more memory than a DFD configuration, with or without fusion. The overall frontier consists of DFD configurations on every pair.
At the low-memory end (Table~\ref{tab:memmatched}), DFD with head-only checkpointing is 2.7--3.3$\times$ (A100) and 2.3--2.8$\times$ (H200) faster than neuraloperator's FP32 training with 3.5--3.8$\times$ less memory, and 3.5--4.3$\times$ (A100) and 3.0--3.7$\times$ (H200) faster than neuraloperator with per-block checkpointing, with 2.3--2.4$\times$ less memory.
Fusion is what makes this memory cheap (Table~\ref{tab:memmatched-full}): without it, the same transforms need per-block checkpointing to reach comparable memory, at 1.35--2.02$\times$ the step time.

\begin{table}[!tbp]
\centering
\caption{DFD with head-only checkpointing against neuraloperator, batch 16: neuraloperator's step time and peak memory divided by DFD's, over the nine datasets (per dataset, and for DFD without fusion, in Table~\ref{tab:memmatched-full}).}
\label{tab:memmatched}
\small
\adjustbox{max width=\linewidth}{\begin{tabular}{l | r r | r r}
\toprule
DFD + head ckpt vs & \multicolumn{2}{c|}{A100-80GB} & \multicolumn{2}{c}{H200} \\
 & time & memory & time & memory \\
\midrule
neuralop FP32 & 2.67--3.32$\times$ & 3.51--3.77$\times$ & 2.34--2.76$\times$ & 3.51--3.77$\times$ \\
neuralop FP32 + ckpt & 3.46--4.28$\times$ & 2.28--2.40$\times$ & 3.04--3.65$\times$ & 2.28--2.41$\times$ \\
\bottomrule
\end{tabular}
}
\end{table}

\subsection{Memory}
\label{sec:exp-mem}

\begin{table}[!tbp]
\centering
\caption{Memory kept for the backward pass, PlanetSWE ($256\times512$), batch 16, H200, in units of one FP16 hidden activation (0.5 GB); more configurations in Table~\ref{tab:membreak-full}.}
\label{tab:membreak}
\small
\adjustbox{max width=\linewidth}{\begin{tabular}{l r r r}
\toprule
Method & kept for backward & Fourier layers & lifting + projection \\
\midrule
DFD without fusion (autograd) & 16.1 & 7.1 & 9.2 \\
\textbf{DFD} & 13.1 & 4.2 & 9.2 \\
\bottomrule
\end{tabular}
}
\end{table}

Autograd keeps two full-resolution tensors per Fourier layer and DFD keeps one (Table~\ref{tab:membreak}), as Section~\ref{sec:skip} predicts; compiling the model does not change autograd's count (Table~\ref{tab:membreak-full}).
Lifting and projection keep more than all Fourier layers together, which is why head-only checkpointing pairs well with DFD.
The saving buys larger batches (Table~\ref{tab:capacity}): with head-only checkpointing, DFD fits 3.4--3.8$\times$ the batch of neuraloperator in FP32 (6$\times$ at $2048^2$ on the A100) and at every grid size the largest batch is reached by a DFD configuration.

\begin{table}[!tbp]
\centering
\caption{Largest training batch on an A100-80GB (H200 in Table~\ref{tab:capacity-h200}).}
\label{tab:capacity}
\small
\adjustbox{max width=\linewidth}{
\begin{tabular}{l r r r r }
\toprule
Method & $256^2$ & $512^2$ & $1024^2$ & $2048^2$ \\
\midrule
nop FP32 & 115 & 28 & 7 & 1 \\
nop FP32+ckpt & 182 & 47 & 10 & 2 \\
nop AMP & 136 & 34 & 8 & 2 \\
\midrule
DFD, no fusion & 248 & 62 & 15 & 3 \\
DFD, no fusion+ckpt & 347 & 88 & 23 & 5 \\
DFD, no fusion+compile(budget) & 375 & 96 & 25 & 6 \\
DFD, no fusion+ckpt heads & 294 & 73 & 18 & 4 \\
DFD & \textbf{288} & \textbf{75} & \textbf{19} & \textbf{4} \\
DFD+ckpt & \textbf{383} & \textbf{102} & \textbf{25} & \textbf{6} \\
DFD+ckpt heads & \textbf{406} & \textbf{102} & \textbf{25} & \textbf{6} \\
\midrule
DFD+ckpt heads vs nop FP32 & 3.5$\times$ & 3.6$\times$ & 3.6$\times$ & 6.0$\times$ \\
DFD+ckpt heads vs nop FP32+ckpt & 2.2$\times$ & 2.2$\times$ & 2.5$\times$ & 3.0$\times$ \\
\bottomrule
\end{tabular}
}
\end{table}

\subsection{Accuracy}
\label{sec:exp-conv}

\begin{figure}[!tbp]
\centering
\includegraphics[width=\linewidth]{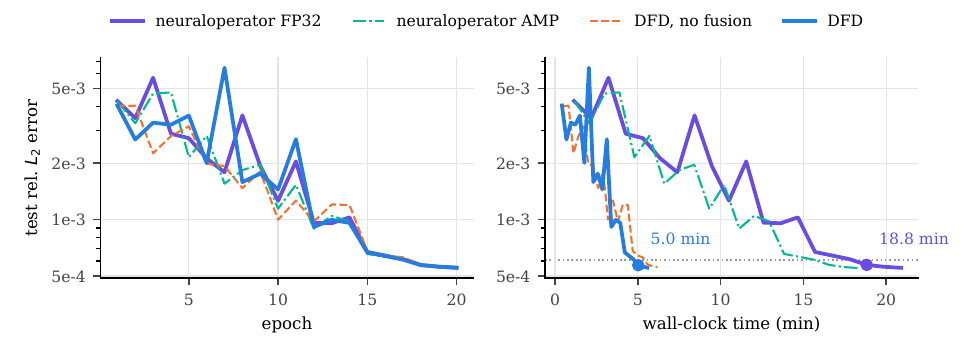}
\caption{2D Navier--Stokes, H200, seed 0. Dotted line: within 10\% of the FP32 run's final error.}
\label{fig:conv}
\end{figure}

We train The Well's FNO on 2D Navier--Stokes at $256^2$ in the setting of \citet{li2021fno} for 20 epochs, from the same initial weights and batch order for every method, with three seeds; the FP16 methods use FP32 master weights~\cite{micikevicius2018mixed}.
DFD ends within 0.2\% of the FP32 test error and reaches it 3.7$\times$ sooner (Table~\ref{tab:conv}, Figure~\ref{fig:conv}); per epoch, all four configurations lie on top of each other within the noise.

\begin{table}[!tbp]
\centering
\caption{2D Navier--Stokes, predicting the change to the next frame; three seeds, H200.}
\label{tab:conv}
\small
\adjustbox{max width=\linewidth}{
\begin{tabular}{l r r r r r r}
\toprule
Method & final error & vs FP32 & min to FP32 error & speedup & total (min) & peak (GB) \\
\midrule
neuraloperator FP32 & 5.43e-04 & 1 & 17.8--18.8 & 1 & 20.9 & 16.4 \\
neuraloperator AMP & 5.43e-04 & 0.997--1.003$\times$ & 15.6--16.5 & 1.1$\times$ & 18.4 & 14.5 \\
DFD FP16, no fusion & 5.47e-04 & 1.003--1.010$\times$ & 5.3--5.6 & 3.4$\times$ & 6.2 & 9.6 \\
\textbf{DFD FP16} & 5.44e-04 & 1.002$\times$ & 4.8--5.0 & 3.7$\times$ & 5.6 & 9.1 \\
\bottomrule
\end{tabular}
}
\end{table}

\subsection{Inference}
\label{sec:exp-infer}

\begin{table}[!tbp]
\centering
\caption{Inference at batch 8 on the A100 (CUDA Graph replay). FP32: neuraloperator; DFD compiled, with and without fusion.}
\label{tab:infer}
\small
\adjustbox{max width=\linewidth}{\begin{tabular}{l r | r r r | r r}
\toprule
 & & \multicolumn{3}{c|}{DFD vs neuraloperator FP32} & \multicolumn{2}{c}{DFD without fusion} \\
Dataset & $H\times W$ & FP32 ms & DFD ms & speedup & ms & gain from fusion \\
\midrule
\multicolumn{7}{l}{\emph{A100-80GB}} \\
Gray--Scott & 128$\times$128 & 5.94 & 1.31 & \textbf{4.5$\times$} & 1.76 & \textbf{1.34$\times$} \\
Shear flow & 256$\times$512 & 44.18 & 8.19 & \textbf{5.4$\times$} & 10.13 & \textbf{1.24$\times$} \\
Turb.\ rad.\ layer & 384$\times$128 & 16.81 & 3.38 & \textbf{5.0$\times$} & 4.62 & \textbf{1.37$\times$} \\
Active matter & 256$\times$256 & 22.65 & 4.73 & \textbf{4.8$\times$} & 5.94 & \textbf{1.26$\times$} \\
Acoustic maze & 256$\times$256 & 22.23 & 4.50 & \textbf{4.9$\times$} & 5.85 & \textbf{1.30$\times$} \\
PlanetSWE & 256$\times$512 & 44.15 & 8.62 & \textbf{5.1$\times$} & 10.68 & \textbf{1.24$\times$} \\
Rayleigh--B\'enard & 512$\times$128 & 22.10 & 4.39 & \textbf{5.0$\times$} & 5.87 & \textbf{1.34$\times$} \\
Euler quadrants & 512$\times$512 & 87.11 & 16.91 & \textbf{5.2$\times$} & 20.18 & \textbf{1.19$\times$} \\
Helmholtz staircase & 1024$\times$256 & 87.75 & 16.65 & \textbf{5.3$\times$} & 20.81 & \textbf{1.25$\times$} \\
\bottomrule
\end{tabular}
}
\end{table}

DFD is 2.5--5.5$\times$ (A100) and 2.3--4.7$\times$ (H200) faster than the fastest valid neuraloperator configuration at all 27 points (nine datasets, batches 1, 8 and 32; Table~\ref{tab:infer}).
Fusion contributes 1.09--1.37$\times$ of this on the A100.

\subsection{Fourier-layer stacks}
\label{sec:exp-kernel}

\begin{figure}[!tbp]
\centering
\includegraphics[width=\linewidth]{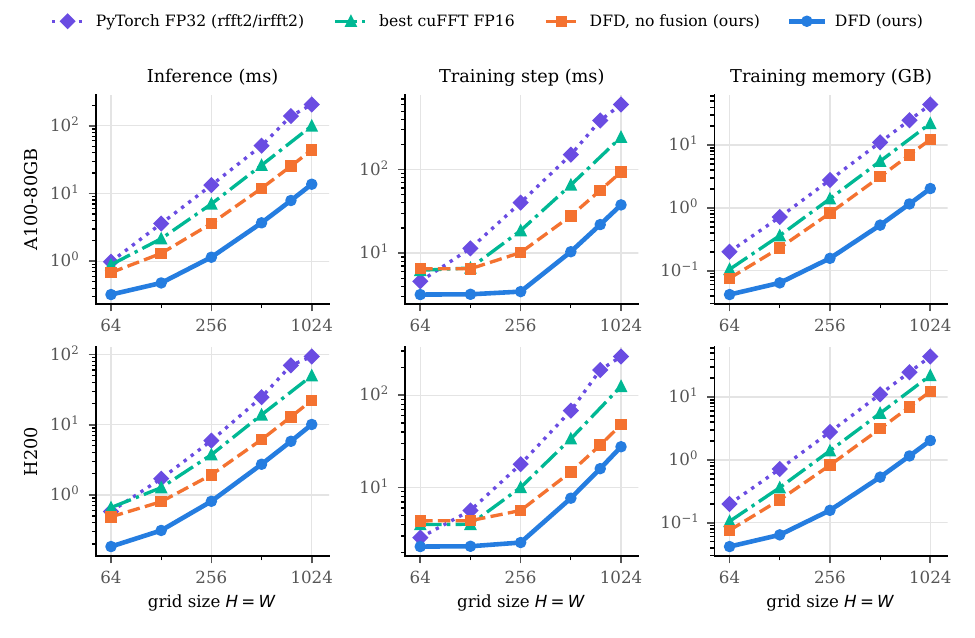}
\caption{Four stacked Fourier layers, batch 16. Both forms of DFD against PyTorch FP32 and the best FP16 cuFFT pipeline (the fastest one that is accurate at that grid size).}
\label{fig:layer}
\end{figure}

Without lifting and projection, the fused kernels are the whole computation.
On four stacked Fourier layers ($C=64$, $16\times16$ modes), DFD is the fastest and leanest implementation at every grid size on both GPUs (Figure~\ref{fig:layer}).
In inference it is 3.1--17.6$\times$ (A100) and 3.2--12.1$\times$ (H200) faster than FP32 PyTorch, and 2.8--7.3$\times$ and 3.6--5.1$\times$ faster than the best FP16 cuFFT pipeline; a training step is up to 17.7$\times$ (A100) and 11.7$\times$ (H200) faster than FP32 PyTorch and up to 6.5$\times$ and 4.5$\times$ faster than FP16 cuFFT.
Fusion accounts for 2.1--3.2$\times$ (A100) and 2.2--2.7$\times$ (H200) of the inference gain, 2.0--2.9$\times$ and 1.7--2.2$\times$ of the training gain, and up to 6$\times$ of the training memory.
At $1024^2$ and batch 16 on the A100, inference takes 13.7 ms and 2.0 GB with DFD, 44.1 ms without fusion (3.2$\times$), 99.7 ms with the fastest valid FP16 cuFFT pipeline (7.3$\times$) and 206 ms and 24 GB in FP32 PyTorch (15$\times$, 12$\times$).
A training step takes 37.8 ms and 2.0 GB, against 93.6 ms and 12.3 GB without fusion (2.5$\times$, 6.0$\times$) and 602 ms and 44 GB in FP32 (15.9$\times$, 21.7$\times$); on the H200 the time ratios are 1.7$\times$ and 9.5$\times$ with the same memory.

\section{Related work}
\label{sec:related}

\paragraph{Gradients in the frequency domain.}
FFT-based training of convolutional networks computes the forward pass and both gradients of a convolution as pointwise products in the Fourier domain, reusing each transform across the three~\cite{mathieu2014fft,vasilache2015fbfft}, and \citet{ko2017frequency} train CNNs entirely in the frequency domain with approximate frequency-domain nonlinearities.
DFD works with truncated transforms: by the adjoint closure, the backward pass of the truncated pair is again the truncated pair with the weights $\Da$, so the gradients of a spectral layer stay on the kept modes, only the truncated spectrum is stored, and the nonlinearity is applied exactly in the spatial domain, on chip.

\paragraph{IO-aware and fused kernels.}
FlashAttention~\cite{dao2022flashattention,dao2024flashattention2} established tiling and recomputation for exact attention, and FlashFFTConv~\cite{fu2024flashfftconv} maps long FFT convolutions onto Tensor Cores with a Monarch decomposition~\cite{dao2022monarch} for models such as Hyena~\cite{poli2023hyena}.
DFD applies the same principles to truncated spectral layers, where the structure that makes recomputation cheap is the adjoint closure of the truncated transforms.

\paragraph{Accelerating FNOs.}
TurboFNO~\cite{wu2025turbofno} fuses FFT, GEMM and inverse FFT for the FNO forward pass; DFD extends fusion to the backward pass and to the memory kept for it.
DRIFT~\cite{drift2026} computes only the retained modes with a partial DFT built from per-dimension basis matrices, which shrinks the communication of distributed FNOs to the size of the retained modes.
DFD uses the same matrix form of the truncated DFT on a single GPU, adds frequency residency across layers, and derives its training kernels from the adjoint structure; the two are complementary.

\paragraph{Memory-efficient training of neural operators.}
\citet{tu2024mixed} analyze and enable mixed-precision FNO training; TensorGRaD~\cite{loeschcke2025tensorgrad} compresses gradients and optimizer states; factorized and tensorized FNOs~\cite{tran2023ffno,kossaifi2024tfno} reduce the parameter count.
These lower the precision of stored tensors, the size of gradients and optimizer states, or the parameter count; DFD reduces how many full-resolution tensors are kept for the backward pass.
Generic remedies for activation memory, checkpointing~\cite{chen2016checkpoint}, optimal and selective rematerialization~\cite{jain2020checkmate,korthikanti2023reducing} and offloading~\cite{ren2021zerooffload}, are our baselines: DFD reaches their memory at lower cost and composes with them.

\paragraph{FFT libraries.}
cuFFT~\cite{nvidia_cufft}, cuFFTDx~\cite{nvidia_cufftdx}, VkFFT~\cite{tolmachev2023vkfft}, FFTW~\cite{frigo2005fftw} and Tensor Core FFTs~\cite{li2021tcfft} compute full transforms; when only a few modes are kept, the matrix form computes only those, and fusion with the surrounding operations matters more than the transform algorithm.

\section{Limitations}
\label{sec:limits}

DFD's fused kernels cover the Fourier layers; the lifting and projection networks run as in the original model.
A layer with a pointwise skip connection keeps its input for the backward pass, so full frequency residency holds for pure spectral layers.
The kernels take power-of-two mode counts.
The kernels and the experiments cover 2D FNOs on a single GPU; the adjoint closure holds in any dimension, and 3D FNOs are the next target.

\section{Conclusion}
\label{sec:conclusion}

The gradient of a truncated spectral operator is a truncated spectral operator.
DFD builds on this to keep training in the frequency domain: one family of fused kernels computes both passes, and the backward pass needs only the spectrum and the layer input.
On The Well, with the benchmark's own FNO, DFD trains 2.4--3.5$\times$ faster than neuraloperator at the accuracy of FP32 training, with a better time--memory trade-off than checkpointing, compiler rematerialization or offloading.
On the Fourier layers themselves, a training step at $1024^2$ is 16$\times$ faster with 22$\times$ less memory than FP32 PyTorch.

\bibliographystyle{plainnat}
\bibliography{refs}

\appendix

\section{Proofs}
\label{app:proofs}

\paragraph{Proposition~\ref{prop:adjoint}.}
For $x\in\mathbb{R}^{H\times W}$ and $G\in\mathbb{C}^{M_h\times M_w}$,
\begin{align*}
\langle G,\A(x)\rangle
&= \Re\sum_{k,l}\conj{G_{kl}}\sum_{h,w}(F_h)_{kh}\,x_{hw}\,(F_w)_{lw}
 = \sum_{h,w}x_{hw}\,\Re\sum_{k,l}G_{kl}\,\conj{(F_h)_{kh}}\,\conj{(F_w)_{lw}} \\
&= \big\langle \Re(F_h^{H}G\conj{F_w}),\,x\big\rangle,
\end{align*}
using $\Re\conj{q}=\Re q$ and that $x$ is real. Hence $\A^{*}(G)=\Re(F_h^{H}G\conj{F_w})=\Sy(G\Da^{-1})$.
For $Z\in\mathbb{R}^{H\times W}$ and $Y\in\mathbb{C}^{M_h\times M_w}$,
\begin{align*}
\langle Z,\Sy(Y)\rangle
&= \Re\sum_{h,w}Z_{hw}\sum_{k,l}\conj{(F_h)_{kh}}\,Y_{kl}\,\alpha_l\,\conj{(F_w)_{lw}}
 = \Re\sum_{k,l}Y_{kl}\,\conj{\alpha_l\textstyle\sum_{h,w}(F_h)_{kh}Z_{hw}(F_w)_{lw}} \\
&= \big\langle \A(Z)\Da,\,Y\big\rangle,
\end{align*}
so $\Sy^{*}(Z)=\A(Z)\Da$. \qed

\paragraph{Corollary~\ref{cor:backward}.}
Apply the chain rule to $a=\sigma(z)$, $z=\Sy(\hat Y)+b+W_{\mathrm{loc}}x$, $\hat Y_k=\hat X_kW_k$, $\hat X=\A(x)$ and use Proposition~\ref{prop:adjoint} for the two transforms. For the complex product $\hat Y_k=\hat X_kW_k$ under the real inner product, the adjoints with respect to $W_k$ and $\hat X_k$ are $\hat X_k^{H}d\hat Y_k$ and $d\hat Y_kW_k^{H}$. \qed

\paragraph{Proposition~\ref{prop:io}.}
(i) In the standard implementation, \texttt{rfft2}, \texttt{irfft2} and the mixing are linear; the mixing keeps the small $\hat X$, and the activation keeps its full-resolution input $z_\ell$ for $\sigma'$. DFD keeps $\hat Y_\ell$ (Algorithm~\ref{alg:bwd} reads nothing else besides the incoming gradient), plus the network input for the entry transform's weight-free backward.
(ii) Algorithms~\ref{alg:fwd} and~\ref{alg:bwd} read and write only spectra, the bias and the basis slices $F_h[:,T]$ and $F_w[:,T']$; the bases have $(H+W)M$-scale size and are shared by all programs. A materialized activation is written once and read at least once per layer.
(iii) A program holds $\hat Y$ (and $d\hat X$), the accumulators, $U$ (and $G$), $V$ and one $b_h\times b_w$ tile.
The FLOP count follows from the matrix shapes: per program, the height stages of the inverse and forward transforms cost $8HM_hM_w$ FLOPs each and the width stages $4HWM_w$ each; the backward kernel evaluates three height stages ($U$, $G$ and the accumulation into $d\hat Y$) and three width stages ($Z$, $dA$ and $V$). \qed

For reference, the standard implementation of one pure spectral layer moves the following full-resolution tensors per forward pass: \texttt{rfft2} reads $x$ and writes the half spectrum; \texttt{irfft2} writes a zero-filled half spectrum, reads it and writes $z$; the bias addition and the activation each read and write a full tensor. The backward pass repeats a similar sequence in reverse.

\section{Real inverse transforms and the Hermitian $l=0$ column}
\label{app:hermitian}

A real signal's 2D spectrum satisfies $Y_{-k,0}=\conj{Y_{k,0}}$ on the $l=0$ column. If a mixing weight breaks this symmetry, the spectrum handed to \texttt{irfft2} has no real inverse, and implementations resolve the ambiguity differently: in our tests, CPU and GPU (cuFFT) results of \texttt{irfft2} on such spectra differ by 2.1--12.5\% in relative $L_2$ for $W\ge128$, where cuFFT switches to a different real-to-complex algorithm. Projecting the $l=0$ column of each weight to Hermitian symmetry (the DC entry real, the unpaired negative frequency zero, the negative frequencies the conjugates of the positive ones) removes the ambiguity: $\Sy$, CPU \texttt{irfft2} and cuFFT then agree to $2\times10^{-7}$. Our benchmarks apply this projection to the initial weights of every method.

\section{Additional results}
\label{app:more}

\begin{table}[!tbp]
\centering
\caption{Training step time at batch 16 on all nine datasets, as Table~\ref{tab:train}.}
\label{tab:train-full}
\small
\adjustbox{max width=\linewidth}{\begin{tabular}{l r | r r r}
\toprule
Dataset & $H\times W$ & neuralop ms & DFD ms & speedup \\
\midrule
\multicolumn{5}{l}{\emph{A100-80GB}} \\
Gray--Scott & 128$\times$128 & 28.0 & 11.1 & \textbf{2.54$\times$} \\
Shear flow & 256$\times$512 & 237.5 & 69.1 & \textbf{3.44$\times$} \\
Turb.\ rad.\ layer & 384$\times$128 & 86.3 & 27.1 & \textbf{3.19$\times$} \\
Active matter & 256$\times$256 & 108.7 & 35.9 & \textbf{3.03$\times$} \\
Acoustic maze & 256$\times$256 & 121.2 & 34.9 & \textbf{3.47$\times$} \\
PlanetSWE & 256$\times$512 & 237.3 & 70.2 & \textbf{3.38$\times$} \\
Rayleigh--B\'enard & 512$\times$128 & 111.5 & 34.6 & \textbf{3.22$\times$} \\
Euler quadrants & 512$\times$512 & 466.5 & 150.9 & \textbf{3.09$\times$} \\
Helmholtz staircase & 1024$\times$256 & 469.5 & 149.7 & \textbf{3.14$\times$} \\
\midrule
\multicolumn{5}{l}{\emph{H200}} \\
Gray--Scott & 128$\times$128 & 13.8 & 5.8 & \textbf{2.36$\times$} \\
Shear flow & 256$\times$512 & 99.4 & 33.5 & \textbf{2.97$\times$} \\
Turb.\ rad.\ layer & 384$\times$128 & 39.0 & 13.7 & \textbf{2.84$\times$} \\
Active matter & 256$\times$256 & 48.1 & 18.5 & \textbf{2.60$\times$} \\
Acoustic maze & 256$\times$256 & 50.5 & 17.7 & \textbf{2.85$\times$} \\
PlanetSWE & 256$\times$512 & 99.3 & 33.8 & \textbf{2.93$\times$} \\
Rayleigh--B\'enard & 512$\times$128 & 50.7 & 17.8 & \textbf{2.85$\times$} \\
Euler quadrants & 512$\times$512 & 197.2 & 68.6 & \textbf{2.88$\times$} \\
Helmholtz staircase & 1024$\times$256 & 197.5 & 68.4 & \textbf{2.89$\times$} \\
\bottomrule
\end{tabular}
}
\end{table}

\begin{table}[!tbp]
\centering
\caption{The low-memory end, batch 16, per dataset: DFD with head-only checkpointing, and the time and memory of neuraloperator and of DFD without fusion divided by DFD's.}
\label{tab:memmatched-full}
\small
\adjustbox{max width=\linewidth}{\begin{tabular}{l r r | r r | r r | r r}
\toprule
 & \multicolumn{2}{c|}{DFD + head ckpt} & \multicolumn{2}{c|}{vs neuralop FP32} & \multicolumn{2}{c|}{vs neuralop FP32 + ckpt} & \multicolumn{2}{c}{vs no fusion + ckpt} \\
Dataset & ms & GB & time & mem. & time & mem. & time & mem. \\
\midrule
\multicolumn{9}{l}{\emph{A100-80GB}} \\
Gray--Scott & 11.3 & 0.65 & \textbf{2.67$\times$} & \textbf{3.77$\times$} & \textbf{3.46$\times$} & \textbf{2.40$\times$} & \textbf{1.65$\times$} & \textbf{1.21$\times$} \\
Shear flow & 72.7 & 5.58 & \textbf{3.27$\times$} & \textbf{3.59$\times$} & \textbf{4.21$\times$} & \textbf{2.33$\times$} & \textbf{1.37$\times$} & \textbf{1.18$\times$} \\
Turb.\ rad.\ layer & 28.2 & 2.06 & \textbf{3.06$\times$} & \textbf{3.62$\times$} & \textbf{3.99$\times$} & \textbf{2.34$\times$} & \textbf{1.77$\times$} & \textbf{1.19$\times$} \\
Active matter & 37.8 & 2.86 & \textbf{3.23$\times$} & \textbf{3.51$\times$} & \textbf{4.15$\times$} & \textbf{2.28$\times$} & \textbf{1.56$\times$} & \textbf{1.17$\times$} \\
Acoustic maze & 36.8 & 2.76 & \textbf{3.30$\times$} & \textbf{3.62$\times$} & \textbf{4.24$\times$} & \textbf{2.34$\times$} & \textbf{1.58$\times$} & \textbf{1.18$\times$} \\
PlanetSWE & 74.7 & 5.55 & \textbf{3.18$\times$} & \textbf{3.60$\times$} & \textbf{4.10$\times$} & \textbf{2.34$\times$} & \textbf{1.35$\times$} & \textbf{1.18$\times$} \\
Rayleigh--B\'enard & 36.2 & 2.76 & \textbf{3.32$\times$} & \textbf{3.61$\times$} & \textbf{4.28$\times$} & \textbf{2.34$\times$} & \textbf{1.79$\times$} & \textbf{1.18$\times$} \\
Euler quadrants & 157.5 & 11.25 & \textbf{2.96$\times$} & \textbf{3.56$\times$} & \textbf{3.81$\times$} & \textbf{2.32$\times$} & \textbf{1.35$\times$} & \textbf{1.18$\times$} \\
Helmholtz staircase & 155.9 & 11.12 & \textbf{3.01$\times$} & \textbf{3.60$\times$} & \textbf{3.88$\times$} & \textbf{2.34$\times$} & \textbf{1.40$\times$} & \textbf{1.18$\times$} \\
\midrule
\multicolumn{9}{l}{\emph{H200}} \\
Gray--Scott & 6.2 & 0.65 & \textbf{2.34$\times$} & \textbf{3.77$\times$} & \textbf{3.04$\times$} & \textbf{2.41$\times$} & \textbf{2.02$\times$} & \textbf{1.01$\times$} \\
Shear flow & 36.0 & 5.58 & \textbf{2.76$\times$} & \textbf{3.59$\times$} & \textbf{3.65$\times$} & \textbf{2.33$\times$} & \textbf{1.64$\times$} & 0.99$\times$ \\
Turb.\ rad.\ layer & 14.7 & 2.06 & \textbf{2.65$\times$} & \textbf{3.62$\times$} & \textbf{3.50$\times$} & \textbf{2.34$\times$} & \textbf{1.56$\times$} & 1.00$\times$ \\
Active matter & 19.8 & 2.86 & \textbf{2.55$\times$} & \textbf{3.51$\times$} & \textbf{3.37$\times$} & \textbf{2.28$\times$} & \textbf{1.41$\times$} & \textbf{1.17$\times$} \\
Acoustic maze & 19.0 & 2.76 & \textbf{2.65$\times$} & \textbf{3.62$\times$} & \textbf{3.50$\times$} & \textbf{2.34$\times$} & \textbf{1.42$\times$} & 1.00$\times$ \\
PlanetSWE & 36.7 & 5.55 & \textbf{2.71$\times$} & \textbf{3.60$\times$} & \textbf{3.59$\times$} & \textbf{2.34$\times$} & \textbf{1.62$\times$} & 0.99$\times$ \\
Rayleigh--B\'enard & 19.1 & 2.76 & \textbf{2.65$\times$} & \textbf{3.61$\times$} & \textbf{3.51$\times$} & \textbf{2.34$\times$} & \textbf{1.59$\times$} & 1.00$\times$ \\
Euler quadrants & 73.9 & 11.25 & \textbf{2.67$\times$} & \textbf{3.57$\times$} & \textbf{3.54$\times$} & \textbf{2.32$\times$} & \textbf{1.60$\times$} & 0.99$\times$ \\
Helmholtz staircase & 73.8 & 11.11 & \textbf{2.68$\times$} & \textbf{3.60$\times$} & \textbf{3.54$\times$} & \textbf{2.34$\times$} & \textbf{1.42$\times$} & 0.99$\times$ \\
\bottomrule
\end{tabular}
}
\end{table}

\begin{table}[!tbp]
\centering
\caption{As Table~\ref{tab:membreak}, with compiled and checkpointed configurations.}
\label{tab:membreak-full}
\small
\adjustbox{max width=\linewidth}{\begin{tabular}{l r r r}
\toprule
Method & kept for backward & Fourier layers & lifting + projection \\
\midrule
DFD without fusion (autograd) & 16.1 & 7.1 & 9.2 \\
DFD without fusion + torch.compile & 16.1 & -- & -- \\
DFD without fusion + compile, memory budget 0.5 & 7.3 & -- & -- \\
\textbf{DFD} & 13.1 & 4.2 & 9.2 \\
\textbf{DFD} + per-layer checkpoint & 5.0 & -- & -- \\
\bottomrule
\end{tabular}
}
\end{table}

\begin{table}[!tbp]
\centering
\caption{Largest training batch on an H200 (141 GB). $\geq$512: the search cap.}
\label{tab:capacity-h200}
\small
\adjustbox{max width=\linewidth}{
\begin{tabular}{l r r r r }
\toprule
Method & $256^2$ & $512^2$ & $1024^2$ & $2048^2$ \\
\midrule
nop FP32 & 207 & 53 & 12 & 3 \\
nop FP32+ckpt & 316 & 79 & 18 & 4 \\
nop AMP & 234 & 58 & 14 & 3 \\
\midrule
DFD, no fusion & 450 & 112 & 28 & 7 \\
DFD, no fusion+ckpt & $\geq$512 & 167 & 41 & 10 \\
DFD, no fusion+compile(budget) & $\geq$512 & 167 & 44 & 11 \\
DFD, no fusion+ckpt heads & $\geq$512 & 145 & 34 & 8 \\
DFD & $\geq$512 & \textbf{131} & \textbf{32} & \textbf{8} \\
DFD+ckpt & $\geq$512 & \textbf{181} & \textbf{45} & \textbf{11} \\
DFD+ckpt heads & $\geq$512 & \textbf{180} & \textbf{45} & \textbf{11} \\
\midrule
DFD+ckpt heads vs nop FP32 & $\geq$2.5$\times$ & 3.4$\times$ & 3.8$\times$ & 3.7$\times$ \\
DFD+ckpt heads vs nop FP32+ckpt & $\geq$1.6$\times$ & 2.3$\times$ & 2.5$\times$ & 2.8$\times$ \\
\bottomrule
\end{tabular}
}
\end{table}

\paragraph{neuraloperator 2.0.0.}
Against the current neuraloperator 2.0.0, taking the fastest valid of its FP32, compiled and half-precision paths at each point, DFD's inference is 2.48--5.36$\times$ faster on the A100 and 2.26--4.42$\times$ on the H200 across all 27 points. In FP32 on the A100, 2.0.0 is 1--7\% slower than 0.3.0, the version The Well pins and the one in our training comparison.

\section{Timing and validity rules}
\label{app:rules}

Inference: each method is captured once into a CUDA Graph and replayed; we report the mean time per replay. Training: eager steps, mean over timed steps after warm-up. A configuration is valid at a point only if its relative $L_2$ error against the FP32 reference is below $10^{-2}$ (inference: output; training: gradient of the first lifting weight). FP16 cuFFT with unnormalized scaling exceeds this threshold from $256^2$ (error 0.036 at $256^2$, 0.61 at $1024^2$) and is excluded there; with orthonormal scaling it stays valid. FP16 cuFFT rejects non-power-of-two sizes. For compiled configurations, compilation state is reset between methods so that no method reuses another's compiled graph, and the capacity search recompiles for every attempt. Every job records the GPU, driver and code commit; raw JSON lines are released with the code.

\end{document}